\documentclass[conference]{IEEEtran}
\IEEEoverridecommandlockouts

\usepackage{cite}
\usepackage{amsmath,amssymb,amsfonts}
\usepackage{algorithmic}
\usepackage{graphicx}
\usepackage{textcomp}
\usepackage{multirow}
\usepackage{array}
\usepackage{booktabs}

\usepackage{xcolor}
\def\BibTeX{{\rm B\kern-.05em{\sc i\kern-.025em b}\kern-.08em
    T\kern-.1667em\lower.7ex\hbox{E}\kern-.125emX}}
\begin{document}

\title{C2F-GCR: A "Coarse-to-Fine" Two-Stage Generative Method for Craniofacial Reconstruction}

\author{
\IEEEauthorblockN{
Longqian Ma\textsuperscript{1},
Wei Hu\textsuperscript{1},
Wenfeng Zhang\textsuperscript{1},
Yi Zhang\textsuperscript{1},
Pan Zeng\textsuperscript{1},
Wen Yang\textsuperscript{1}\textsuperscript{*},
Tao Jia\textsuperscript{1}\textsuperscript{*}
}
\IEEEauthorblockA{
\textsuperscript{1}\textit{School of Computer and Information Science, Chongqing Normal University}\\
Chongqing, China\\
\{2024210516116, wei369.workstation, itzhangwf, zhangyii, zengpan, yangwen, tjia\}@cqnu.edu.cn
}
}

\maketitle

\begin{abstract}
Craniofacial reconstruction aims to restore facial appearance from skull characteristics by modeling the intrinsic correspondence between cranial structures and facial morphology, thereby supporting identity recognition. To address the limitations of existing craniofacial reconstruction methods in feature representation and texture detail generation, this paper proposes a coarse-to-fine generative craniofacial reconstruction framework, termed C2F-GCR. In the coarse reconstruction stage, a facial structural reconstruction network is developed, together with a dual-pooling self-modulated feature fusion module that enables collaborative integration of global structural and local detailed features, achieving joint representation of cranial global morphology and key facial regions. In addition, a multi-scale partial convolution attention mechanism is introduced to optimize the feature discrimination strategy of the discriminator, thereby enhancing the structural consistency of the generated faces. In the refinement stage, a facial realism reconstruction network is constructed. By incorporating a multi-domain joint optimization loss, the global facial morphology and local texture details are jointly constrained, which effectively corrects structural deviations while enhancing fine-grained texture representation. Experimental results demonstrate that the reconstructed facial images generated by C2F-GCR achieve a similarity of 94\% to real facial images and outperform existing methods in both visual realism and objective evaluation metrics.
\end{abstract}


\section{Introduction}
Craniofacial reconstruction is an important research direction at the intersection of forensic anthropology, archaeology, and computer vision. Its primary objective is to reconstruct the corresponding facial soft-tissue morphology based on cranial anatomical structures, thereby assisting in individual identity recognition\cite{Liang2024SkulltoFaceA3}. At present, craniofacial reconstruction methods can be broadly categorized into three main approaches: traditional manual craniofacial reconstruction, computer-assisted craniofacial reconstruction, and deep learning-based craniofacial reconstruction.

Traditional manual reconstruction relies on expert knowledge and soft-tissue thickness data, making it time-consuming and subjective. To improve efficiency and objectivity, computer-assisted methods have been developed, mainly comprising knowledge-based models\cite{Cheng2022MultilevelLD} and statistical learning models\cite{Shui2017APM}. The former establish skull-to-face mappings using anatomical priors and expert knowledge, as in Gietzen et al.\cite{Gietzen2018AMF}, but struggle to accommodate individual variations. The latter learn morphological relationships through statistical modeling. For example, Li et al.\cite{Li2014CraniofacialRB} employ statistical shape model analysis, which has limited capacity to capture complex nonlinear relationships, local structures, and fine textures.

In recent years, deep learning has driven craniofacial reconstruction toward data-driven generative methods, including general-purpose generative models and task-specific approaches. Among general-purpose models, Pix2Pix \cite{Isola2016ImagetoImageTW} and CycleGAN\cite{Zhu2017UnpairedIT} learn cross-domain mappings through conditional constraints and cycle consistency, respectively, providing basic frameworks for skull-to-face translation. StegoGAN\cite{Wu2024StegoGANLS} introduces latent variables to enhance generative diversity but lacks explicit anatomical constraints. Diffusion models, such as DDPM\cite{ho2020denoising} and BBDM\cite{li2023bbdm}, further improve generation quality and stability by progressively denoising data distributions. To address the structural characteristics of craniofacial reconstruction, CR-GAN\cite{li2022cr}, CFR-GAN\cite{Lin2021CFRGANAG}, and FPM-GAN\cite{wen2026fpm} enhance reconstruction through structural constraints, end-to-end mapping, and multi-scale frequency-domain features, respectively. Zhao et al.\cite{Zhao2024IntrinsicMR}, Pan et al.\cite{Pan2024FromST}, and Zhang et al.\cite{Zhang2022AnEC} further explore morphology-constrained, Siamese-network-based, and 3D representation-driven approaches. More recently, CR-DM\cite{zhang2025cr} and ICCR-Diff\cite{Zhang2025ICCRDiffIA} improve structural consistency and generation stability through conditional guidance and identity preservation. Nevertheless, existing methods still struggle to balance craniofacial feature modeling and local texture recovery, making it difficult to achieve both global structural accuracy and realistic details.

Despite the effectiveness of these approaches, most rely on 3D modeling. 3D craniofacial reconstruction is constrained by the scarcity of high-quality paired data and the complexity of modeling irregular structures such as point clouds and meshes, making it difficult to reliably learn the mapping between cranial and facial morphology. To reduce modeling complexity, researchers have increasingly formulated craniofacial reconstruction as a 2D conditional generation problem, modeling skull-to-face mapping as a “structure-to-appearance” generation process. Previous studies have shown that 2D image generation can effectively learn the mapping between structure and texture\cite{Yeh2024ImageIB}, while multi-view projection can preserve key facial morphological information\cite{Liang2024SkulltoFaceA3}. Lin et al.\cite{Lin2021CFRGANAG} further demonstrated the feasibility of 2D image translation for 3D reconstruction. Accordingly, GANs\cite{Goodfellow2014GenerativeAN} and diffusion models have been widely adopted for 2D craniofacial reconstruction. GANs provide strong structural generation capability but are prone to structural distortions and missing details, whereas diffusion models generally achieve better texture recovery and visual realism but lack explicit geometric constraints from the skull, resulting in limited structural consistency. Therefore, jointly preserving cranial structural fidelity and facial detail remains a key challenge in 2D generative craniofacial reconstruction.

Based on the above analysis, we propose a two-stage coarse-to-fine framework for craniofacial reconstruction to address the insufficient representation of craniofacial features and inadequate recovery of texture details in existing methods. In the coarse reconstruction stage, we develop a facial structural reconstruction network that models global structure through dual pooling and global variance modeling, while incorporating a local detail branch to enhance features in key regions, thereby jointly capturing global contours and local morphology. A multi-scale partial convolution attention mechanism is further introduced into the discriminator to improve the assessment of structural consistency and facial morphological plausibility. In the refinement stage, we develop a facial realism refinement network that progressively refines the coarse reconstruction through joint multi-domain optimization, correcting local deviations and enhancing texture details while preserving the stability of the overall structure. The main contributions of this work are threefold:
\begin{itemize} 
\item This paper proposes a novel coarse-to-fine two-stage craniofacial reconstruction framework, aimed at addressing the limitations of insufficient craniofacial feature representation and inadequate facial texture detail.
\item In the coarse reconstruction stage, a facial structural reconstruction network is designed. This network balances the representation of global cranial structure and key facial region features, while enhancing the reconstruction of structural consistency and the discriminator’s capability to evaluate facial plausibility.
\item In the fine reconstruction stage, a facial realism enhancement network is developed. This network enforces constraints from three perspectives—pixel-level consistency, local perceptual correlation, and frequency-domain distribution consistency—to jointly optimize global structure and local texture details, ensuring both structural fidelity and realism in the reconstructed results.
\end{itemize}

\section{METHODS}
This paper proposes a coarse-to-fine craniofacial reconstruction network (C2F-GCR), with the overall framework illustrated in Fig. 1. The model consists of two stages: in the coarse reconstruction stage, a facial structural reconstruction network is developed to establish global facial morphology and key regional structures; in the fine reconstruction stage, a facial realism enhancement network is designed to correct structural deviations and improve local texture realism.
\begin{figure*}[htbp]  
    \centering
    \includegraphics[width=1\linewidth]{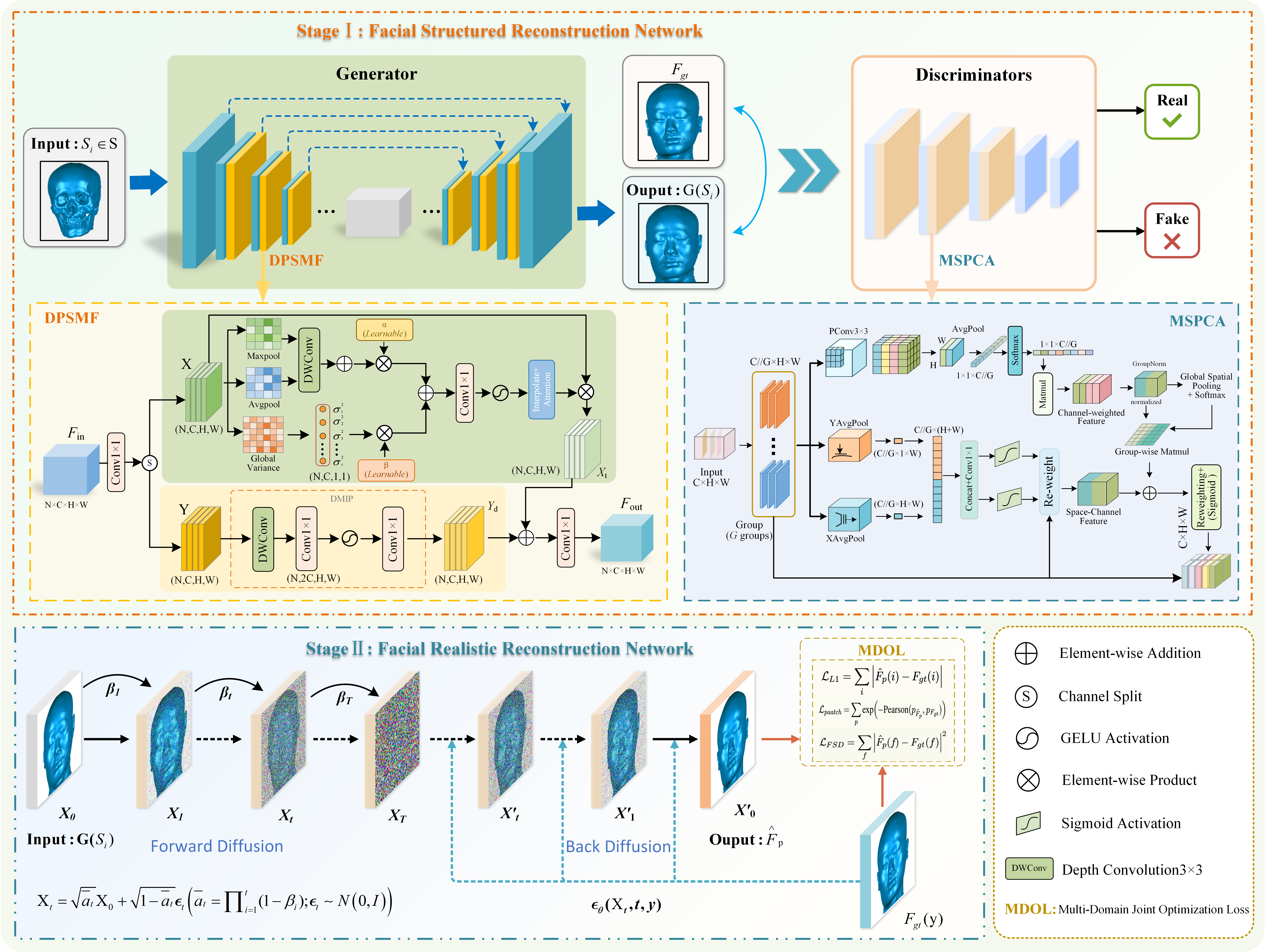}
    \caption{Network architecture diagram of C2F‑GCR. The first stage is the coarse reconstruction process, which employs a structured facial reconstruction network. Here, DPSMF denotes Dual-Pooling Self-Modulated Feature Fusion Module, and MSPAC represents the Multi‑Scale Partial convolutional Attention mechanism. The second stage is the fine reconstruction process, which utilizes a realistic facial refinement network. MDOL indicates the Multi‑Domain Optimization Loss.}
    \label{fig:pconv3x3}
\end{figure*}
\subsection{Facial Structural Reconstruction Network}
To capture the nonlinear mapping between skull and facial features, we adopt Pix2Pix as the coarse reconstruction backbone. To address detail loss and limited regional attention in conventional U-Net architectures, we introduce a Dual-pooling Self-modulated Feature Fusion (DPSMF) module into the generator. Additionally, to overcome the discriminator’s fixed receptive field and limited multi-scale perception, we design a Multi-Scale Partial Convolution Attention (MSPCA) mechanism to improve adversarial training stability and global structural consistency.

\subsubsection{Dual-Pooling Self-Modulated Feature Fusion Module}
To capture both global skull morphology and key facial features, we propose a DPSMF module that jointly models global spatial relationships and local features through parallel structure-aware and detail-enhancement branches, improving structural consistency and key-region representation.

Specifically, the input features are expanded via a 1×1 convolution and then split into global structure and local detail branches to model overall morphology and key-region features, respectively. The global branch generates a spatial attention mask by combining dual pooling and variance, adaptively modulating the input features to enhance global structural representation:
\begin{equation}
\begin{aligned}
X_l = X \odot \text{Upsample}\Big(
    &\text{GELU}\big(
        \text{Conv}_{1\times1}\big(
            \text{DW\_Pool}(X) \cdot \alpha \\
            &+ \sigma^2(X) \cdot \beta
        \big)
    \big)
\Big)
\end{aligned}
\label{eq:modulation_multi}
\end{equation}
Here, DW\_Pool(X) denotes the fusion of max- and average-pooled features processed by depthwise separable convolutions, $\sigma^2(X)$ denotes the spatial variance of the input features, $\alpha$ and $\beta$ are learnable weights, and $\odot$ denotes element-wise multiplication. The local branch extracts fine textures using depthwise separable and pointwise convolutions, capturing facial organ and contour details to complement the final representation. Finally, the globally modulated features and local detail features are added element-wise and fused via a 1×1 convolution to produce the output. By integrating global structure and local details through self-modulation, the module enhances key-region representations while preserving overall facial structure, improving reconstruction realism and structural consistency.

\subsubsection{Multi-Scale Partial Convolution Attention Mechanism}
The conventional Pix2Pix uses a 70×70 PatchGAN that focuses on local regions, limiting joint modeling of global structure and key regions due to its fixed receptive field. Standard convolutions may also introduce channel redundancy. Although multi-scale mechanisms enhance hierarchical feature modeling\cite{Huang2025PricoMSPM}, channel reduction and complex pooling may cause information loss. To address these limitations, we design the MSPCA module.

Specifically, the input features are first divided into multiple subspaces to reduce channel redundancy. XAvgPool, YAvgPool, and partial convolution (PConv 3×3) then extract multi-scale spatial features. These features are concatenated and processed by a 1×1 convolution and a sigmoid function to generate attention weights for enhancing salient regions. Meanwhile, global pooling and matrix mapping enable cross-group feature interaction, followed by GroupNorm and Softmax for feature reweighting. PConv 3×3 operates on only a subset of channels, reducing computational cost while preserving the remaining features. Through multi-scale modeling and selective enhancement, MSPCA improves the discriminator’s ability to assess global structure, local details, and facial morphological consistency.
\subsection{Facial Realism Enhancement Network}
The coarse reconstruction results already exhibit an overall structural consistency; however, they still suffer from local texture deficiencies and structural deviations. To address this issue, this paper proposes a Facial Realism Enhancement Network and constructs a multi-domain joint loss to jointly constrain global structure and local texture in a coordinated manner. By correcting structural deviations while enhancing fine detail recovery, the proposed method improves both the realism and consistency of the reconstructed results.
\subsubsection{DDPM}
Compared with GANs, DDPM offers greater training stability and better texture detail recovery. Since craniofacial reconstruction requires both global skull–face structural consistency and realistic local textures, we employ DDPM to guide the generation process, balancing structural consistency and visual realism.

During forward diffusion, Gaussian noise is gradually added to the real sample $x_0$ until it becomes $x_T$, which approximately follows an isotropic Gaussian distribution. This Markov process is defined as follows:
\begin{equation}
q(x_t | x_{t-1}) = \mathcal{N}\left(x_t; \sqrt{1 - \beta_t} x_{t-1}, \beta_t \mathbf{I}\right), \quad t = 1, \dots, T
\label{eq:forward_diffusion}
\end{equation}
Here, $\beta_t$ is the noise schedule parameter controlling the noise intensity at each step. As $t$ increases, noise progressively obscures the sample’s structural information.

The goal of the reverse process is to gradually remove noise and recover a sample $\hat{x}_0$ that approximates the true data distribution from the random noise sample $x_T$. Its transition probability is modeled as:
\begin{equation}
p_\theta(x_{t-1} | x_t) = \mathcal{N}\left(x_{t-1}; \mu_\theta(x_t, t), \Sigma_\theta(x_t, t)\right)
\label{eq:reverse_diffusion}
\end{equation}
where $\mu_\theta$ and $\Sigma_\theta$ are learned by the neural network parameters $\theta$ to predict the denoised result at step $t$. Through multiple iterations, the model can gradually recover high-quality images.
\subsubsection{Multi-Domain Joint Optimization Loss}
In the texture refinement network, a multi-domain joint optimization loss function is constructed to simultaneously constrain global structure, local texture, and frequency-domain high-frequency information. The overall loss function is formulated as:
\begin{equation}
\mathcal{L}_{total} = \lambda_1 \mathcal{L}_{L_1} + \lambda_2 \mathcal{L}_{patch} + \lambda_3 \mathcal{L}_{FSD}
\label{eq:total_loss}
\end{equation}

where the \(L_1\) loss is used to measure the global consistency between the predicted image \(\hat{F}_p\) and the ground-truth image \(F_{gt}\), ensuring pixel-level consistency between the reconstructed and target images. The \(L_1\) loss is defined as:
\begin{equation}
\mathcal{L}_{L_1} = \sum_i \left| \hat{F}_p(i) - F_{gt}(i) \right|
\label{eq:l1_loss}
\end{equation}

The perceptual patch loss measures the similarity between the predicted image and the target image in local regions using the Pearson correlation coefficient. For each local patch, the perceptual patch loss is formulated as:
\begin{equation}
\mathcal{L}_{patch} = \sum_p \exp\left( - \text{Pearson}(p_{\hat{F}_p}, p_{F_{gt}}) \right)
\label{eq:patch_loss}
\end{equation}
where \(p_{\hat{F}_p}\) and \(p_{F_{gt}}\) denote the pixel values of the predicted image \(\hat{F}_p\) and the target image \(F_{gt}\) within a local patch, respectively. The Pearson correlation coefficient is computed as:
\begin{equation}
\text{Pearson}(p_{\hat{F}_p}, p_{F_{gt}}) = \frac{\sum_i (p_{\hat{F}_p,i} - \overline{p_{\hat{F}_p}})(p_{F_{gt},i} - \overline{p_{F_{gt}}})}{\sqrt{\sum_i (p_{\hat{F}_p,i} - \overline{p_{\hat{F}_p}})^2 \sum_i (p_{F_{gt},i} - \overline{p_{F_{gt}}})^2}}
\label{eq:pearson}
\end{equation}
By optimizing local patch similarity, this loss function helps the model recover fine facial details and plays a critical role in detail reconstruction.

The Fourier loss optimizes high-frequency information by comparing differences in the frequency domain, thereby improving the restoration quality of image details. Fourier transforms are applied to the predicted image $\hat{F}_p$ and the target image $F_{gt}$ to obtain their frequency-domain representations $\hat{F}_p(f)$ and $F_{gt}(f)$, respectively:
\begin{equation}
\hat{F}_p(f) = \mathcal{F}(\hat{F}_p), \quad F_{gt}(f) = \mathcal{F}(F_{gt})
\label{eq:fft}
\end{equation}

where \(\mathcal{F}(\cdot)\) denotes the Fourier transform. The Fourier loss is defined by measuring the discrepancy between the reconstructed and target images in the frequency domain:

\begin{equation}
\mathcal{L}_{FSD} = \sum_f \left| \hat{F}_p(f) - F_{gt}(f) \right|^2
\label{eq:fsd_loss}
\end{equation}

To balance optimization objectives at different representation levels, different weights are assigned to each loss component. In this study, the weighting parameters are empirically set as: \(\lambda_1 = 0.5\), \(\lambda_2 = 0.3\), and \(\lambda_3 = 0.2\).

\section{Experimental Results and Analysis}

\subsection{Experimental Settings}
\textbf{Implementation Details:} The proposed model is implemented based on PyTorch and trained on an NVIDIA GeForce RTX 4060 Ti GPU. During training, the network employs the Adam optimizer with an initial learning rate of 1e‑4, a decay coefficient of 0.9999, and a batch size of 8. The model is trained for a total of 300 epochs.

\textbf{Datasets:} The dataset used in this study is consistent with that constructed and adopted in our previous work\cite{wen2026fpm}.

\textbf{Evaluation Metrics:} This study employs five objective evaluation metrics, including the Structural Similarity Index Measure (SSIM)\cite{Martini2025MeasuringOI}, Learned Perceptual Image Patch Similarity (LPIPS)\cite{xu2025fast}, Peak Signal-to-Noise Ratio (PSNR)\cite{Martini2025MeasuringOI}, Fréchet Inception Distance (FID)\cite{jayasumana2024rethinking}, and facial similarity\cite{Mensah2024FaceNetRA}. Among them, the facial similarity metric is computed using the standard implementation of the FaceNet model\cite{Mensah2024FaceNetRA}.

\subsection{Quantitative Evaluation}
\subsubsection{Comparison with Deep Learning Methods}
To validate the superiority of the proposed method, several state-of-the-art craniofacial reconstruction and image generation approaches are selected for comparison. The comparative methods include CFR-GAN, StegoGAN, DDPM, BBDM, FPM-GAN, and CR-DM. Five objective evaluation metrics are employed in this study, including SSIM, LPIPS, PSNR, FID, and facial similarity. Figure 2 presents the visual comparison results between the proposed method and current image generation approaches, while Table 1 reports the corresponding quantitative evaluation results of the reconstructed images.
\begin{figure}[htbp]
    \centering
    \includegraphics[width=1\linewidth]{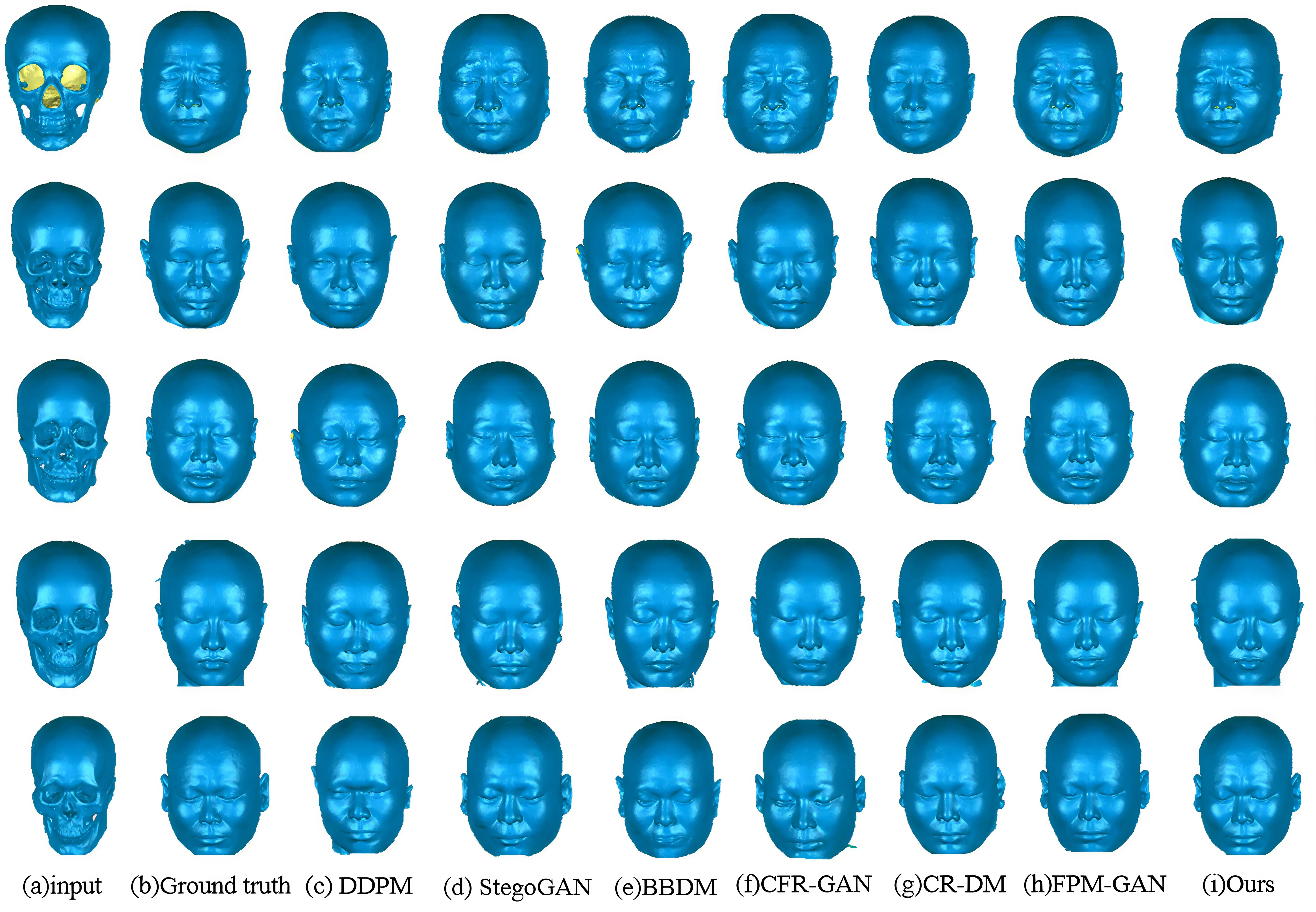} 
    \caption{Visual results of the proposed method and current image generation approaches. Five randomly selected samples are presented in the figure. From a visual perspective, the proposed method (C2F-GCR) outperforms the comparative methods in both overall contour consistency and local texture clarity.}
    \label{fig:visual_comparison}
\end{figure}
\begin{table}[htbp]
  \centering
  \caption{Objective evaluation results of craniofacial reconstruction for the proposed method and image generation approaches. The proposed method (C2F-GCR) outperforms all comparative methods across multiple metrics, including SSIM, LPIPS, PSNR, FID, and facial similarity.}
  \setlength{\tabcolsep}{5.5pt} 
  \small 
  \begin{tabular}{c c c c c c}
    \toprule
    Method & SSIM$\uparrow$ & LPIPS$\downarrow$ & PSNR$\uparrow$ & FID$\downarrow$ & Similarity$\uparrow$ \\
    \midrule
    DDPM & 0.80 & 0.25 & 26.32 & 31.07 & 78.58\% \\
    StegoGAN & 0.82 & 0.22 & 27.92 & 30.88 & 83.65\% \\
    BBDM & 0.85 & 0.24 & 30.61 & 35.08 & 87.71\% \\
    CFR-GAN & 0.86 & 0.20 & 31.43 & 36.27 & 90.03\% \\
    CR-DM & 0.88 & 0.12 & 34.62 & 22.13 & 91.42\% \\
    FPM-GAN & 0.90 & 0.14 & 35.51 & 25.37 & 93.33\% \\
    Ours & \textbf{0.92} & \textbf{0.087} & \textbf{37.14} & \textbf{18.31} & \textbf{94.97\%} \\
    \bottomrule
  \end{tabular}
  \label{tab:metrics_vs_generative}
\end{table}

As shown in Fig. 2, the proposed method preserves facial geometric structure and overall contour while achieving superior restoration of local texture details, thereby producing reconstruction results that are closer to real facial appearance. As reported in Table 1, the proposed method achieves the best performance across all evaluation metrics. These results fully demonstrate the superiority of the proposed model in craniofacial reconstruction, particularly in terms of perceptual quality and similarity preservation.

StegoGAN performs poorly in craniofacial reconstruction, mainly due to its limited modeling capacity, which makes it difficult to capture the complex nonlinear mapping between skulls and faces, resulting in noticeable deviations in facial geometric structure. Both DDPM and BBDM struggle to jointly model geometric structure and fine-detail restoration: DDPM lacks sufficient capability to model complex structural relationships, leading to inaccurate global structure reconstruction, while BBDM focuses more on global feature modeling and therefore shows limited ability in recovering local textures and intricate geometric details. In contrast, CFR-GAN, CR-DM, and FPM-GAN achieve better performance in preserving global structure but still suffer from insufficient local texture detail. CFR-GAN exhibits weak high-frequency texture representation, leading to overly smooth results. CR-DM is constrained by limited conditional guidance capability, which may cause local blurring and semantic misalignment. Although FPM-GAN enhances structural consistency, its insufficient multi-scale feature fusion limits its ability to finely model key regions. Different from these methods, the proposed coarse-to-fine dual-stage craniofacial reconstruction framework first restores the overall facial contour and major anatomical structures through a structural reconstruction network and then further refines local texture and detail representations via a facial realism enhancement network, thereby producing more realistic and accurate craniofacial reconstruction results.
\subsubsection{Error Analysis and Comparison of Generated Faces}
To comprehensively evaluate the accuracy of the reconstructed faces, the 2D reconstruction results were converted into 3D facial models using TripoSG\cite{Li2025TripoSGH3} and compared with the corresponding ground-truth 3D faces. Only CR-DM and FPM-GAN were included in the 3D evaluation because their 2D reconstruction results exhibited relatively superior structural integrity and detail preservation, making them representative for comparison. The remaining methods were excluded due to their large reconstruction errors, which limited the significance of 3D evaluation. Figure 3 presents the reconstructed 3D models and the corresponding error heatmaps for different methods, where blue indicates smaller reconstruction errors and red indicates larger errors.

\begin{figure}[htbp]
    \centering
    \includegraphics[width=1\linewidth]{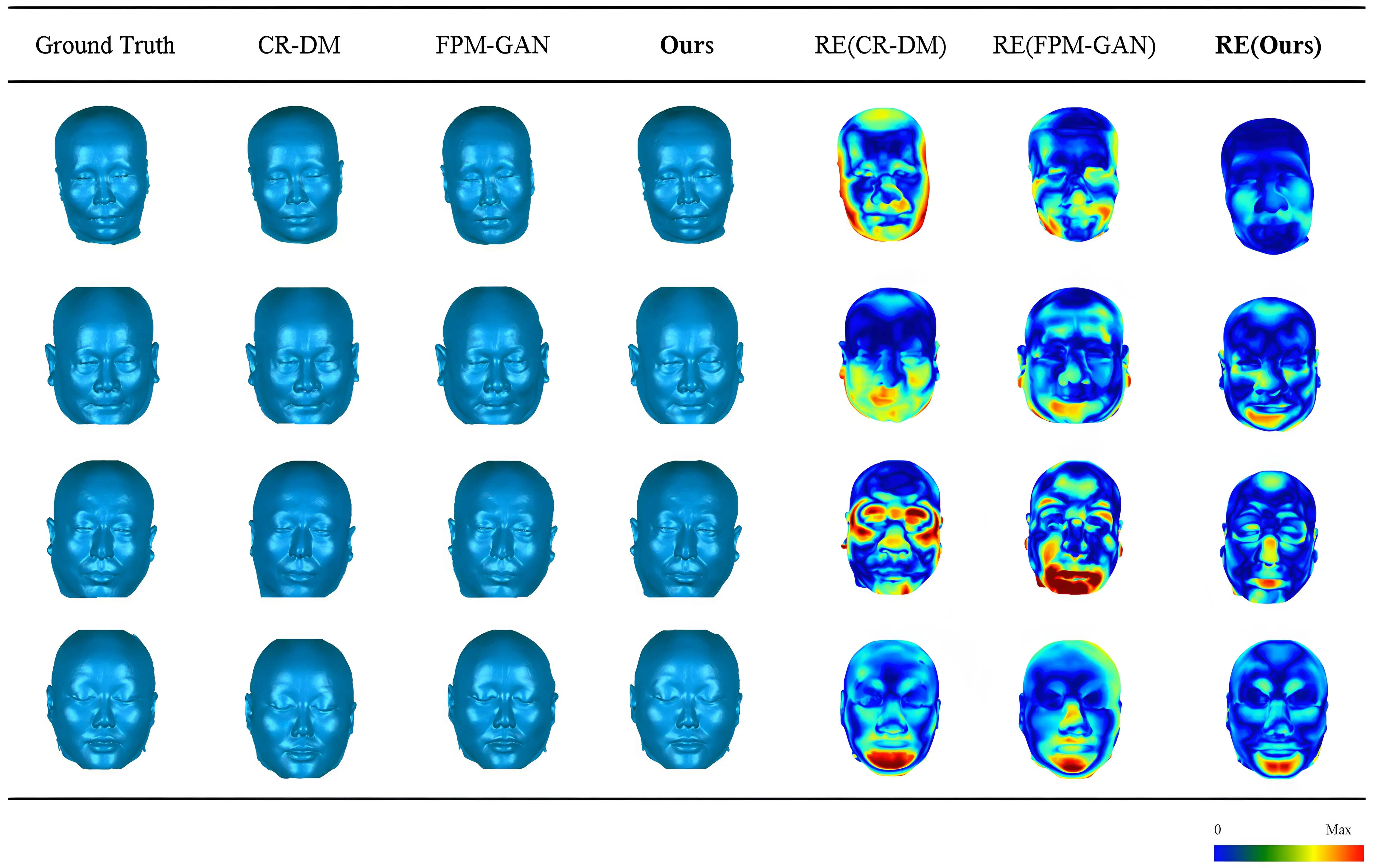} 
    \caption{Visual comparison between the proposed method and traditional craniofacial reconstruction methods. Visually, the proposed method (C2F-GCR) produces results that are closer to the ground-truth facial images.}
    \label{fig:visual_comparison}
\end{figure}

\begin{table*}[t]
\centering
\renewcommand{\arraystretch}{1.2} 
\caption{Objective evaluation metrics of the ablation experiments. The results demonstrate that the proposed dual-stage network design, as well as the three key modules (DPSMF, MSPCA, and MDOL), are all effective.}
\begin{tabular}{cccccccccc}
\toprule
\multirow{2}{*}{Number} & \multicolumn{5}{c}{Settings} & \multirow{2}{*}{SSIM$\uparrow$} & \multirow{2}{*}{LPIPS$\downarrow$} & \multirow{2}{*}{FID$\downarrow$} & \multirow{2}{*}{Similarity$\uparrow$} \\
\cmidrule{2-6} 
 & Pix2Pix & DPSMF & MSPCA & DDPM & $L_{mdol}$ & & & & \\
\midrule
1 & \checkmark & & & & & 0.75 & 0.28 & 41.44 & 75.31\% \\
2 & \checkmark & \checkmark & & & & 0.80 & 0.20 & 30.84 & 81.64\% \\
3 & \checkmark & \checkmark & \checkmark & & & 0.83 & 0.18 & 28.91 & 84.09\% \\
4 & \checkmark & \checkmark & \checkmark & \checkmark & & 0.88 & 0.11 & 24.16 & 92.46\% \\
5 & \checkmark & \checkmark & \checkmark & \checkmark & \checkmark & \textbf{0.92} & \textbf{0.087} & \textbf{18.31} & \textbf{94.97\%} \\
\bottomrule
\end{tabular}
\label{tab:ablation}
\end{table*}
The qualitative results show that the proposed method achieves lower reconstruction errors across both the overall facial contour and local detail regions, with the error heatmaps dominated by blue areas, indicating a high degree of consistency with the ground-truth 3D models. In contrast, CR-DM and FPM-GAN exhibit noticeable errors in critical facial regions, as reflected by the large yellow and red areas in their error heatmaps, suggesting inferior performance in preserving fine details and maintaining geometric consistency. These results further demonstrate that the proposed method provides robust and reliable modeling of the complex skull-to-face mapping, enabling more accurate recovery of local details while preserving global structural consistency.
\subsection{Ablation Study}
\subsubsection{Impact of Different Modules on Experimental Results}
To investigate the impact of each module on the craniofacial reconstruction results, ablation experiments are conducted in this study. The DPSMF, MSPCA, DDPM, and multi-domain joint optimization loss (MDOL) modules are progressively introduced. SSIM, LPIPS, FID, and facial similarity are used as evaluation metrics. Figure 4 visually presents the reconstruction results under different component combinations, while Table 2 reports the corresponding quantitative evaluation results for each module configuration.
\begin{figure}[htbp]
    \centering
    \includegraphics[width=1\linewidth]{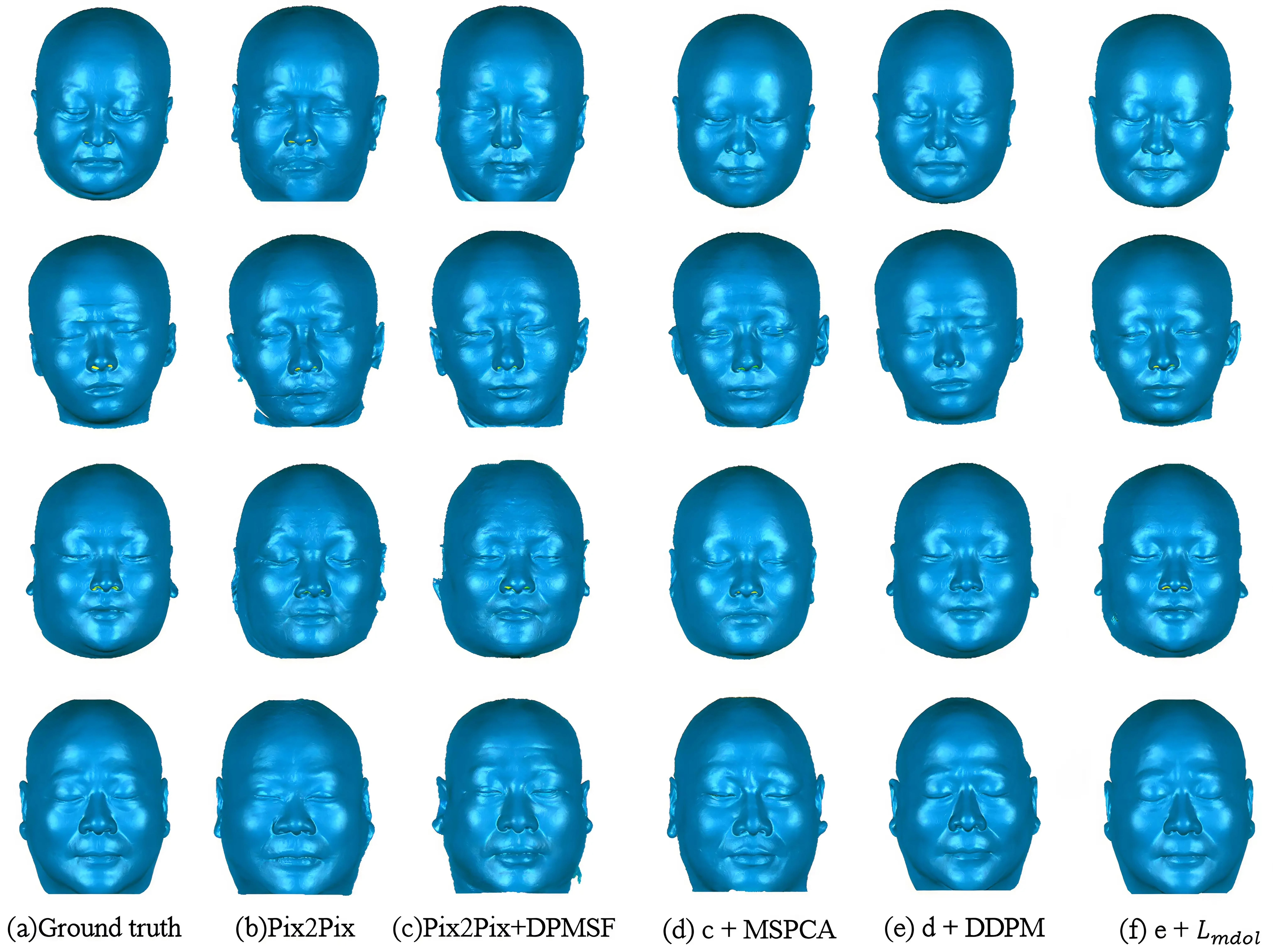} 
    \caption{Effects of different component modules of the proposed method on reconstruction results. From a visual perspective, the proposed method (f) achieves the best performance in both overall contour consistency and local texture clarity.}
    \label{fig:visual_comparison}
\end{figure}

As shown in Fig. 4 and Table 2, the ablation experiments validate the effectiveness of each proposed module. In the coarse reconstruction stage, Pix2Pix struggles to recover facial details and structural information, resulting in outputs with significant deviations. After incorporating DPSMF, facial structural reconstruction is improved through fine-grained feature learning, with notable enhancements in the details of key facial components. The subsequent introduction of MSPCA further strengthens generation stability, reducing iterative noise and improving reconstruction consistency. In the fine reconstruction stage, DDPM progressively refines facial details and restores local characteristics such as skin textures, leading to a substantial improvement in reconstruction quality. When combined with MDOL, the model further enhances detail restoration, producing results that are closer to real facial appearances. Overall, the proposed model demonstrates the best performance in the experiments, with each component playing a critical role in the effectiveness of C2F-GCR. Therefore, all modules introduced in this work are effective and jointly contribute to achieving optimal facial image generation results.
\subsubsection{Impact of Different Weight Parameters on Experimental Results}
In the fine reconstruction stage, we introduce MDOL to improve reconstruction quality. Loss weights are critical to performance. Through empirical analysis and extensive experiments, we varied only the loss weights while keeping all other settings fixed. Ultimately, the optimal weights were: $\lambda_1$ = 0.5, $\lambda_2$ = 0.3, $\lambda_3$ = 0.2. Table 3 shows selected results for different weight configurations.
\begin{table}[t]
\centering
\caption{Objective evaluation metrics for different weight parameters. (partial)}
\setlength{\tabcolsep}{8pt}
\begin{tabular}{@{}cccccccc@{}}
\toprule
\multirow{2}{*}{No.} & \multicolumn{3}{c}{Weight Config.} & \multirow{2}{*}{SSIM$\uparrow$} & \multirow{2}{*}{LPIPS$\downarrow$} & \multirow{2}{*}{FID$\downarrow$} & \multirow{2}{*}{PSNR$\uparrow$} \\
\cmidrule(lr){2-4}
 & $\lambda_1$ & $\lambda_2$ & $\lambda_3$ & & & & \\
\midrule
1 & 0.3 & 0.4 & 0.3 & 0.88 & 0.165 & 28.51 & 31.82 \\
2 & 0.4 & 0.5 & 0.1 & 0.90 & 0.118 & 20.52 & 33.65 \\
3 & 0.4 & 0.2 & 0.4 & 0.89 & 0.132 & 21.89 & 30.78 \\
4 & 0.5 & 0.3 & 0.2 & \textbf{0.92} & \textbf{0.087} & \textbf{18.31} & \textbf{37.14} \\
5 & 0.6 & 0.1 & 0.3 & 0.91 & 0.085 & 23.15 & 34.72 \\
6 & 0.7 & 0.2 & 0.1 & 0.92 & 0.083 & 18.34 & 35.65 \\
7 & 1/3 & 1/3 & 1/3 & 0.87 & 0.170 & 25.43 & 32.54 \\
\bottomrule
\end{tabular}
\label{tab:lambda_ablation}
\end{table}

To evaluate the effect of MDOL loss weights on craniofacial reconstruction, we conducted seven comparative experiments. The results show that the model performs best with $\lambda_1$=0.5, $\lambda_2$=0.3, and $\lambda_3$=0.2. Other weight configurations lead to varying degrees of performance degradation. Specifically, an excessively low $\lambda_1$ weakens global structural constraints, resulting in disproportionate facial features; an excessively high $\lambda_2$ overemphasizes local details, producing an unnatural appearance; an excessively high $\lambda_3$ introduces pronounced textural artifacts, compromising structural consistency and fidelity; and equal weighting fails to prioritize the loss components, reducing reconstruction performance. Overall, the optimal configuration balances global structural preservation and local detail refinement, providing the best strategy for MDOL-based craniofacial reconstruction.

\section{Conclusion and Future Work}
In this study, a coarse-to-fine dual-stage craniofacial reconstruction framework is proposed. In the coarse reconstruction stage, a structure-aware facial reconstruction network is designed to jointly capture global cranial structure and key facial region features, thereby enhancing the structural consistency of the reconstructed face as well as improving its morphological plausibility. In the fine-grained reconstruction stage, a facial realism enhancement network is introduced. Within this network, the MDOL is constructed to progressively refine the coarse reconstruction results. While preserving global structural integrity, it effectively reduces local structural deviations and enhances texture detail representation. Experimental results demonstrate that the proposed method outperforms existing state-of-the-art approaches in craniofacial reconstruction. In future work, the dataset will be further expanded by incorporating craniofacial data from diverse populations, ages, and genders, in order to improve the model’s generalization capability and adaptability.

\section*{Acknowledgements}
This work was supported by the Science and Chongqing Natural Science Foundation General Project(CSTB2026NSCQ-GPX0799, CSTB2025NSCQ-GPX1037, CSTB2023NSCQ-MSX0407, CSTB2025NSCQ-GPX0253) and Chongqing Social Science Planning Project(2025PY15) and Technology Research Project of Chongqing Education Commission(KJQN202600527, KJQN202200565, KJQN202500511) and doctor Research Project of Chongqing Normal University(22XLB018, 21XLB028) and National Natural Science Foundation of China (62271393) and Chongqing Higher Education Teaching Reform Research Project (No. 232063).

\bibliographystyle{unsrt}  

\bibliography{samplec}

\end{document}